\documentclass[a4paper,twoside]{article}
\usepackage[OT1]{fontenc}
\usepackage{epsfig}
\usepackage{subcaption}
\usepackage{calc}
\usepackage{amssymb}
\usepackage{amstext}
\usepackage{amsmath}
\usepackage{amsthm}
\usepackage{multicol}
\usepackage{pslatex}
\usepackage{apalike}
\usepackage{url}
\newcommand{\fullcitelabel}[2]{\expandafter\def\csname b@#1\endcsname{#2}}
\newcommand{\citewithfullnames}[2]{\begingroup#1\cite{#2}\endgroup}
\usepackage{algorithm2e}
\usepackage[bottom]{footmisc}\usepackage{SCITEPRESS}
\usepackage{float}
\usepackage{xcolor}

\clearcaptionsetup{table}
\clearcaptionsetup{figure}
\usepackage{titlesec}
\usepackage[hidelinks]{hyperref}
\titlespacing*{\subsection}{0pt}{8pt}{0pt}

\begin{document}
\title{TECU-Net: Target-Time Event Conditioning and Color Unmixing for Intra-Exposure Image Reconstruction}
\author{\authorname{Xingzhen Song, Chun Xie, Qingyu Wang, Kaihang Zhang and Masato Tsukada}
\affiliation{Graduate School of Systems and Information Engineering, University of Tsukuba, Tsukuba, Ibaraki, Japan}
\email{\{song.xingzhen, xie.chun, wang.qingyu\}@image.iit.tsukuba.ac.jp,\\
kaihang@cmu.iit.tsukuba.ac.jp, tsukada@iit.tsukuba.ac.jp}}
\abstract{Event-based intra-exposure image reconstruction aims to recover sharp RGB images at arbitrary times within the exposure interval from a single motion-blurred RGB image and its corresponding event stream. Existing methods use temporal information from events to model motion during exposure, but aggregating event features across time can obscure the spatial displacements between each temporal bin and the target time. Color mixing can also persist near motion boundaries in the reconstructed frames. To address these issues, we propose the Target-Time Event Conditioning and Unmixing Network (TECU-Net), which incorporates target-time event conditioning and motion-guided color unmixing. TECU-Net aligns event features from each temporal bin to the target time and encodes the corresponding sampling offsets. Together, the aligned features and encoded offsets form a motion context that captures both the scene structure at the target time and how it moves throughout the exposure. This context guides spatial and local frequency-domain processing to address spatially varying motion blur. The color unmixing module uses the same motion context to adaptively sample colors from the blurred image and recombine them using signed weights to suppress unwanted color contributions. With 2.465~M parameters, TECU-Net achieves RGB PSNRs of 33.26~dB on GoPro and 35.18~dB on HighREV. Our code repository is available at \mbox{\url{https://github.com/shigureyoumei/TECU-Net}}.}
\onecolumn \maketitle \normalsize \setcounter{footnote}{0} \vfill

\section{INTRODUCTION}
\label{sec:introduction}

When the camera or an object moves during exposure, a pixel can collect light from different parts of the scene, causing motion blur that softens edges, obscures fine details, and mixes colors. RGB-only restoration models such as NAFNet and Restormer recover sharp images from blurred inputs~\citewithfullnames{\fullcitelabel{chen2022nafnet}{Chen, Chu, Zhang and Sun, 2022}\fullcitelabel{zamir2022restormer}{Zamir, Arora, Khan, Hayat, Khan and Yang, 2022}}{chen2022nafnet,zamir2022restormer}. However, reconstructing a sharp image at a specified time within the exposure interval is more challenging because temporal integration obscures the temporal evolution of the scene, and different motion trajectories can produce similar blurred observations~\citewithfullnames{\fullcitelabel{zhong2023bit}{Zhong, Cao, Ji, Zheng and Sato, 2023}}{zhong2023bit}.

\begin{figure}[!t]
\centering
\includegraphics[width=\columnwidth]{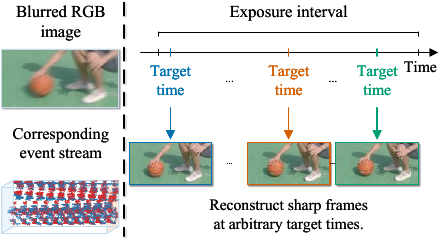}
\caption{Event-guided reconstruction of sharp frames at arbitrary times within an exposure.}
\label{fig:concept}
\end{figure}

Event cameras provide complementary temporal information by asynchronously recording brightness changes at individual pixels during exposure.
Previous studies have used this information to recover a single sharp frame~\cite{sun2022efnet} or multiple sharp frames~\citewithfullnames{\fullcitelabel{song2022ecir}{Song, Huang and Bajaj, 2022}\fullcitelabel{weng2023ebfibe}{Weng, Zhang and Xiong, 2023}}{song2022ecir,zhang2022evdi,weng2023ebfibe,sun2023refid,sun2026tsanet}. In this work, we focus on reconstructing sharp RGB frames at arbitrary times within the exposure interval from a single blurred RGB image and its corresponding event stream (Figure~\ref{fig:concept}).

Existing methods commonly use voxel grids to represent event streams ~\citewithfullnames{\fullcitelabel{zhu2019eventvolume}{Zhu, Yuan, Chaney and Daniilidis, 2019}}{zhu2019eventvolume}, and some aggregate event features into a single spatial feature map~\cite{sun2026tsanet}.
However, moving edges shift across temporal bins, so aggregating event features without alignment can obscure the positions of these edges at the target time. We propose TECU-Net for event-guided reconstruction of sharp frames at arbitrary times within an exposure. Its Target-Time Alignment and Motion Context Encoding (TAMCE) module aligns event features from each bin to the target time. While the aligned features capture scene structures at the target time, the sampling offsets describe how the corresponding spatial locations change throughout the exposure. TAMCE combines the aligned and aggregated features with encoded sampling offsets to form a motion context that guides spatial and local frequency-domain restoration. TECU-Net reuses the encoded event features across different target times and predicts sampling offsets for each one.

During exposure, different surfaces can pass through the same pixel, mixing their colors in the blurred image~\cite{wulff2014layers}. Even when existing methods recover sharp boundaries, colors from different surfaces can remain mixed near these boundaries. We propose Target-Time Color Unmixing (TTCU), which uses the motion context to sample colors from the blurred image and recombine them using signed weights. With only 2.465~M parameters, TECU-Net achieves RGB PSNRs of 33.26~dB on GoPro and 35.18~dB on HighREV, outperforming all compared RGB reconstruction methods on both datasets.

\begin{figure*}[!t]
\centering
\includegraphics[width=\textwidth]{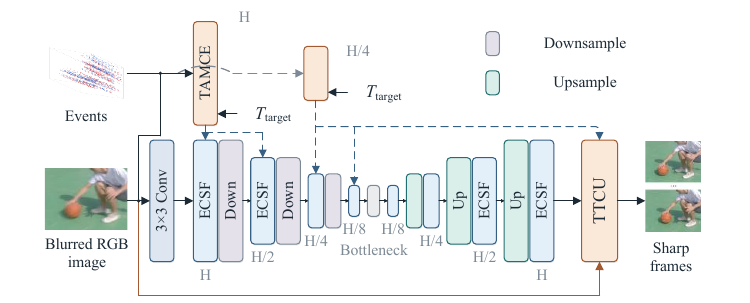}
\caption{Overview of TECU-Net.}
\label{fig:tecu_overview}
\end{figure*}

\section{RELATED WORK}

\label{sec:related}
\subsection{Event-Guided Image Deblurring}
Early event-guided deblurring methods focused on restoring a single sharp frame per exposure. EFNet~\cite{sun2022efnet} uses cross-modal attention to fuse event and image features, demonstrating the value of events as complementary information for single-frame deblurring. CompEvent~\cite{zhong2026compevent} and FEVD~\citewithfullnames{\fullcitelabel{kim2024fevd}{Kim, Cho and Yoon, 2024}}{kim2024fevd} further explore frequency-domain fusion to recover image details attenuated by motion blur. However, these methods do not explicitly model the target time and therefore cannot directly reconstruct frames at arbitrary times within an exposure.

\subsection{Event-Guided Arbitrary-Time Reconstruction}
E-CIR~\cite{song2022ecir} uses events to represent latent intensity as a continuous function of time. EVDI~\cite{zhang2022evdi} learns the mapping from blurred observations to sharp frames at different times, and EBFI-BE~\cite{weng2023ebfibe} extends blurry frame interpolation to unknown exposure durations. REFID~\cite{sun2023refid} uses bidirectional recurrence to fuse event features across time. These methods draw on the event stream through event integration or encoded representations such as voxel grids. TSANet~\cite{sun2026tsanet} uses relative-time attention to aggregate event features for each target time. It also uses event time surfaces to predict a warp that aligns blurred-image features to the target time. However, temporal aggregation alone does not explicitly account for how the same edge moves between bins. We therefore explicitly model the spatial correspondences between individual event bins and the target time.

\section{TECU-NET}

\label{sec:model}
Figure~\ref{fig:tecu_overview} presents TECU-Net. The model takes a blurred RGB image, events recorded during exposure, and a target time $T_{\mathrm{target}}$ within the exposure interval, and reconstructs the corresponding sharp RGB frame. We represent the event stream as an eight-bin voxel grid to balance temporal resolution and computational cost. Finer temporal partitioning increases the cost of recurrent encoding and feature alignment. TAMCE constructs a target-time motion context at full and quarter resolution. Event-Conditioned Spatial--Frequency Fusion (ECSF) blocks use this context to guide spatial and local frequency-domain processing in the encoder and decoder. The Target-Time Color Unmixing (TTCU) module uses the motion context to adaptively sample and combine colors from the blurred RGB image, then combines the estimated chrominance with the luminance restored by the backbone. Figure~\ref{fig:tamce_ecsf} illustrates the TAMCE module and the ECSF block.

\subsection{Target-Time Alignment and Motion Context Encoding}
\label{sec:tamce}
Inspired by REFID~\cite{sun2023refid}, we adapt a bidirectional recurrent neural network to encode the event voxel grid. The network scans the eight temporal bins in the forward and backward directions and fuses the two hidden states at each bin. This lets each encoded bin feature incorporate information from earlier and later bins. We compute the encoded bin features once per exposure and reuse them across different target times, following the reuse principle of OF-AF~\citewithfullnames{\fullcitelabel{fu2026ofaf}{Fu, Liu, Chen, Yang and Deng, 2026}}{fu2026ofaf}.

\begin{figure*}[!t]

\centering
\includegraphics[width=\textwidth]{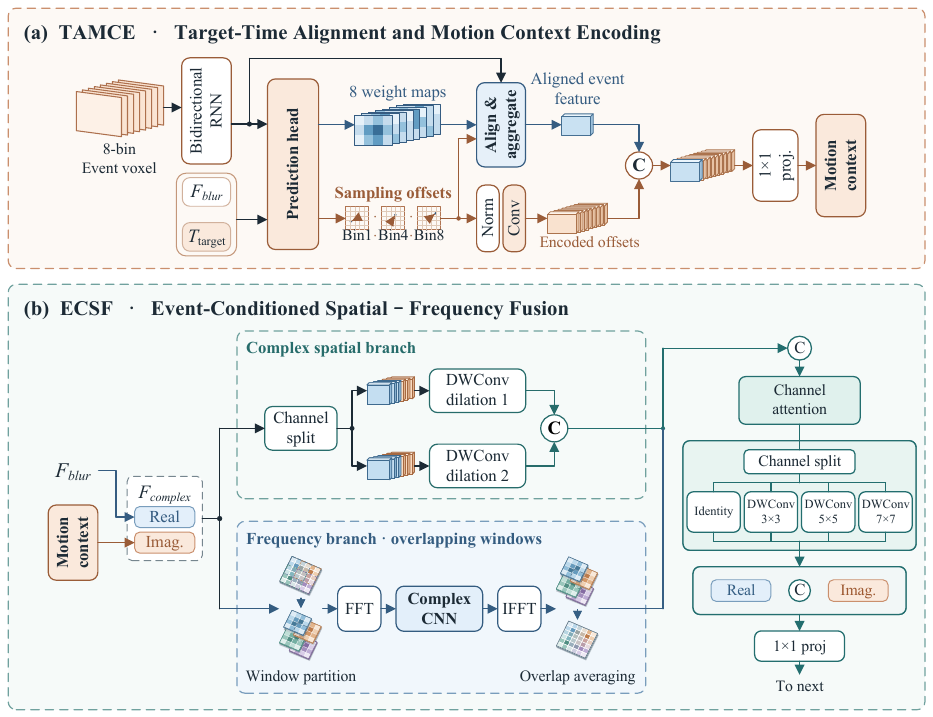}

\caption{Architecture of TAMCE (a) and ECSF (b).}
\label{fig:tamce_ecsf}
\end{figure*}

For a target time $T_{\mathrm{target}}$, the shared prediction head takes the encoded feature of each bin, the blurred-image feature $F_{\mathrm{blur}}$, and an embedding of the target time and its temporal difference from that bin. For each target pixel and bin, it predicts a backward sampling offset and an aggregation score. We use the offsets to sample the bin features by bilinear interpolation and apply a softmax across bins with valid sampling locations to obtain the weight maps in Figure~\ref{fig:tamce_ecsf}(a).
\begin{equation}
\mathbf{F}_{\mathrm{align},\mathrm{target}} = \sum_{i=1}^{8} \alpha_{i,\mathrm{target}}\odot\mathcal{W}\!\left(\mathbf{F}_i,\boldsymbol{\Delta}_{i,\mathrm{target}}\right).
\label{eq:tamce_target}
\end{equation}
Here, $T_{\mathrm{target}}$ denotes the target time. $F_{\mathrm{blur}}$ is the feature extracted from the blurred image, and $\mathbf{F}_i$ is the encoded feature of bin $i$. $\boldsymbol{\Delta}_{i,\mathrm{target}}$ is the backward offset from a target pixel to its sampling location in bin $i$. $\mathcal{W}$ denotes bilinear backward sampling, $\alpha_{i,\mathrm{target}}$ is the per-pixel aggregation weight, and $\odot$ denotes element-wise multiplication. $\mathbf{F}_{\mathrm{align},\mathrm{target}}$ is the aligned and aggregated event feature.

The same sampling offsets are also used to encode motion across the exposure. We normalize the eight offset fields, concatenate them in temporal order, and encode them with a lightweight convolutional network. We then concatenate the encoded offsets with the aligned event feature from Eq.~\ref{eq:tamce_target} and project the result to form the motion context.
\begin{equation}
\mathbf{F}_{\mathrm{mc},\mathrm{target}} = \mathcal{P}\!\left(\mathcal{C}\!\left[\mathbf{F}_{\mathrm{align},\mathrm{target}},\mathbf{F}_{\mathrm{off},\mathrm{target}}\right]\right).
\label{eq:tamce_output}
\end{equation}
Here, $\mathbf{F}_{\mathrm{off},\mathrm{target}}$ and $\mathbf{F}_{\mathrm{mc},\mathrm{target}}$ denote the encoded-offset feature and motion context, respectively, as indicated by $\mathrm{off}$ and $\mathrm{mc}$. $\mathcal{C}$ denotes channel-wise concatenation and $\mathcal{P}$ projection. The remaining symbols follow Eq.~\ref{eq:tamce_target}.

\subsection{Event-Conditioned Spatial--Frequency Fusion Block}
\label{sec:ecsf}
Motion blur attenuates image details differently across spatial frequencies and orientations~\cite{thuan2026fsmnet,zhu2023temporalblur}. The Fourier transform separates these components, so the network can use event cues from moving edges to recover weakened structures~\cite{kim2024fevd}. Spatial convolutions complement this process by capturing local spatial relationships. The Event-Conditioned Spatial--Frequency Fusion (ECSF) block combines both forms of processing. Each ECSF block takes blurred-image features and the motion context from TAMCE. Following CompEvent~\cite{zhong2026compevent}, we project the context to match the image feature channels and use the image features and projected context as the real and imaginary parts of a complex-valued feature, respectively.

The spatial branch splits the input channels into two groups and applies complex-valued depthwise convolutions with dilation rates of one and two, respectively, to capture local structures at different scales. In the frequency branch, we use local Fourier transforms to account for spatially varying motion blur. The spectrum computed over the entire feature map combines frequency information from all spatial locations. To process different regions locally, we divide the features into overlapping 16-by-16 windows with a stride of eight feature pixels and apply the fast Fourier transform (FFT) to each window. Within each window, complex-valued convolution mixes the real and imaginary components so that the motion context can guide the correction of image features. We apply the inverse fast Fourier transform (IFFT) and average the window outputs in overlapping regions.

We then concatenate the outputs of the spatial and frequency branches and fuse them through channel attention and projection. The fused features then pass through a multiscale complex-valued feed-forward network. Finally, we concatenate the real and imaginary parts along the channel dimension and project them to a real-valued feature for the next restoration stage.

\subsection{Target-Time Color Unmixing}
\label{sec:ttcu}
\begin{figure}[!t]
\centering
\includegraphics[width=0.96\columnwidth]{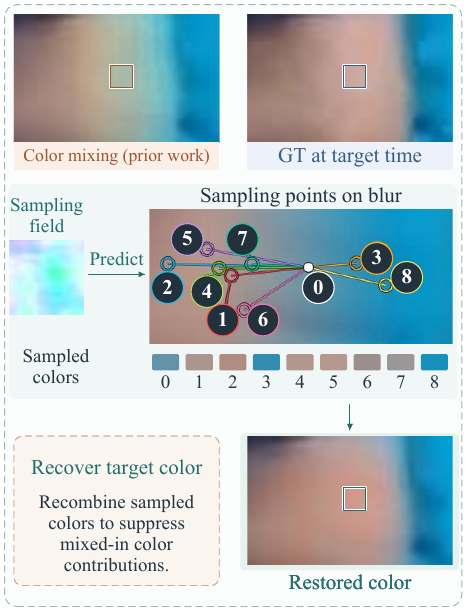}
\caption{Target-time color unmixing. TTCU samples the blurred image and combines the sampled colors with signed weights to reduce color mixing near a motion boundary. GT denotes the ground-truth sharp image at the target time.}
\label{fig:ttcu}
\end{figure}

Even after the backbone sharpens an edge, colors can remain mixed across it (Figure~\ref{fig:ttcu}). Nearby pixels may have been covered longer by the surface visible at the target time and thus retain more of its color. TTCU uses motion context to locate these pixels.

At quarter resolution, we concatenate the motion context with features from the encoded event bins and the downsampled blurred image. From these features, a convolutional head predicts eight 2D offsets and three sets of nine mixing scores per location. We upsample both predictions to full resolution and refine only the scores using decoder features. For each target pixel, we bilinearly sample the original blurred RGB image at the pixel itself and the eight predicted locations.

If all samples contain color from another surface, the target value in an RGB channel may fall outside the sampled range. Nonnegative weighted averages cannot recover such a value. We therefore use signed weights. We exclude out-of-bounds samples and apply softmax separately to each set of scores. We then estimate the target color as
\begin{equation}
\hat{\mathbf{c}}=\sum_{k=0}^{8}\bigl(w_k^{\mathrm{base}}+w_k^{\mathrm{add}}-w_k^{\mathrm{sub}}\bigr)\mathbf{s}_k.
\label{eq:ttcu_unmix}
\end{equation}
Here, $\hat{\mathbf{c}}$ is the estimated RGB color and $\mathbf{s}_k$ the RGB sample at the center ($k=0$) or an offset location ($k=1,\ldots,8$). The superscripts of $w_k$ denote base, additive, and subtractive weights. We add the first two weights and subtract the third, multiply each sample by this signed weight, and sum over all nine locations. Negative weights can cancel unwanted color contributions. Since each set sums to one, the signed weights also sum to one and preserve uniform colors.

Finally, we combine the estimated chrominance (Cb, Cr) with the backbone luminance (Y) in YCbCr space and convert the result back to RGB.

\vspace{-3mm}
\section{EXPERIMENTS}
\label{sec:experiment}
\label{sec:results}
\vspace{-3mm}
\subsection{Settings}
\noindent\textbf{Datasets.}
\label{sec:datasets}
On GoPro~\citewithfullnames{\fullcitelabel{nah2017deep}{Nah, Kim and Lee, 2017}}{nah2017deep}, we average 11 consecutive sharp frames to synthesize blur and use events simulated by ESIM~\citewithfullnames{\fullcitelabel{rebecq2018esim}{Rebecq, Gehrig and Scaramuzza, 2018}}{rebecq2018esim}. On HighREV~\cite{sun2023refid}, we use real events and the provided blurred images synthesized from temporally interpolated frames. Each exposure has 11 sharp reference frames.

\begin{table*}[!t]
\begin{minipage}{\textwidth}
\centering
\caption{Full-resolution deblurring on GoPro and HighREV.}
\label{tab:gopro_comparison}
\begin{minipage}{\textwidth}
\footnotesize
\textit{Notes.} FLOPs/frame are measured at GoPro resolution ($1280\times720$). For each metric, the best result is in \textbf{bold} and the second best is \underline{underlined}. All metrics are ranked separately for RGB and grayscale outputs. For grayscale evaluation, we convert TECU-Net's RGB predictions to grayscale after inference and rank its model costs in the RGB group only. We reimplemented TSANet* from the paper and supplementary material because its implementation code is unavailable.
\end{minipage}
\par\vspace{4pt}
\small
\setlength{\tabcolsep}{3pt}
\renewcommand{\arraystretch}{1.15}
\begin{tabular*}{\textwidth}{@{\extracolsep{\fill}}llrrrrrr@{}}
\hline
 & & \multicolumn{2}{c}{\textbf{GoPro}} & \multicolumn{2}{c}{\textbf{HighREV}} & \multicolumn{2}{c}{\textbf{Model cost}} \\
\cline{3-4}\cline{5-6}\cline{7-8}
\textbf{Category} & \textbf{Method} & \textbf{PSNR (dB)} & \textbf{SSIM} & \textbf{PSNR (dB)} & \textbf{SSIM} & \textbf{GFLOPs/frame} & \textbf{Params (M)} \\
\hline
Event gray & E-CIR~{\normalsize\cite{song2022ecir}} & 29.59 & 0.887 & 32.01 & 0.913 & \textbf{45.25} & 19.227 \\
 & RED~{\normalsize\cite{xu2021red}} & \underline{32.58} & \underline{0.929} & \underline{34.29} & \underline{0.941} & \underline{415.97} & \underline{9.918} \\
 & EVDI~{\normalsize\cite{zhang2022evdi}} & 27.06 & 0.858 & 28.94 & 0.906 & 1693.03 & \textbf{0.394} \\
 & \textbf{TECU-Net (Ours)} & \textbf{33.81} & \textbf{0.941} & \textbf{35.84} & \textbf{0.953} & --- & --- \\
\hline
RGB-only & BiT~{\normalsize\cite{zhong2023bit}} & 27.30 & 0.830 & 30.44 & 0.910 & 882.05 & 11.270 \\
 & DeMFI~{\normalsize\cite{oh2022demfi}} & 26.88 & 0.820 & 28.97 & 0.901 & 11888.85 & 7.408 \\
\hline
Event RGB & EBFI-BE~{\normalsize\cite{weng2023ebfibe}} & 32.60 & \underline{0.954} & 33.52 & 0.958 & 2563.00 & \underline{5.694} \\
 & REFID~{\normalsize\cite{sun2023refid}} & \underline{32.92} & 0.953 & \underline{34.70} & \underline{0.963} & 2453.20 & 15.928 \\
 & TSANet*~{\normalsize\cite{sun2026tsanet}} & 29.41 & 0.925 & 32.11 & 0.952 & \textbf{161.40} & 6.437 \\
 & AFB~{\normalsize\cite{jung2025afb}} & 30.79 & 0.936 & 32.51 & 0.952 & 5352.30 & 10.591 \\
 & \textbf{TECU-Net (Ours)} & \textbf{33.26} & \textbf{0.959} & \textbf{35.18} & \textbf{0.966} & \underline{702.97} & \textbf{2.465} \\
\hline
\end{tabular*}
\end{minipage}
\par\vspace{8pt}
\begin{minipage}{\textwidth}
\captionsetup{type*=figure}
\centering\includegraphics[width=\textwidth]{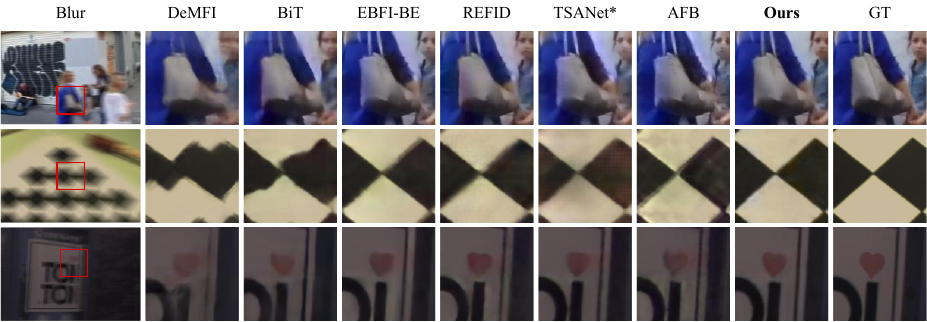}
\caption{Qualitative comparison of RGB deblurring on GoPro and HighREV.}
\label{fig:qualitative_rgb}
\end{minipage}
\end{table*}

\noindent\textbf{Training Settings.}
\label{sec:training}
We train TECU-Net on GoPro using AdamW with an initial learning rate of $10^{-4}$ and a weight decay of $10^{-4}$. We set the cosine annealing schedule to 200,000 iterations and stop training after 150,000 iterations. Training uses a batch size of one exposure window and aligned $256\times256$ crops on a single NVIDIA RTX 3090 Ti. For each window, we randomly select five of the 11 sharp frames as reconstruction targets and optimize only the Charbonnier loss. We initialize HighREV fine-tuning with the exponential moving average (EMA) weights from GoPro and use cosine annealing with an initial learning rate of $10^{-5}$. We check PSNR every 3,000 iterations on $256\times256$ center crops and stop when the range over three consecutive checks falls below 0.05~dB. We use EMA weights with a decay rate of 0.999 for evaluation on both datasets. We retrain all baselines in Table~\ref{tab:gopro_comparison}, including AFB~\citewithfullnames{\fullcitelabel{jung2025afb}{Jung, Cho, Kim, Wang and Yoon, 2025}}{jung2025afb}.

\subsection{Quantitative Comparison}
\label{sec:quantitative}
We evaluate all methods at full resolution on GoPro and HighREV and average PSNR and SSIM over the 11 reference times within each evaluated exposure. As shown in Table~\ref{tab:gopro_comparison}, TECU-Net achieves the highest RGB PSNR and SSIM on both datasets with 2.465~M parameters, the fewest among the compared RGB methods. To report the per-frame cost of TECU-Net, we count the FLOPs for one shared encoding and the reconstruction of all 11 target frames in an exposure window and divide the total by 11, yielding 702.97~GFLOPs per frame. These results show that TECU-Net offers a favorable balance between reconstruction quality and model cost.

\subsection{Qualitative Comparison}
\label{sec:qualitative}
\begin{figure}[!b]
\centering
\includegraphics[width=0.98\columnwidth]{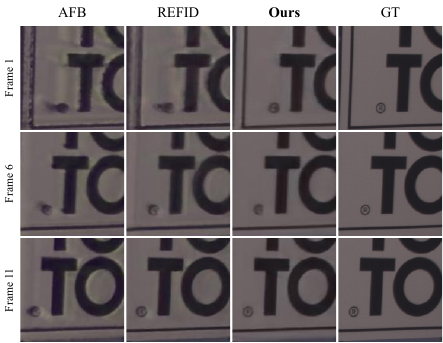}
\caption{Temporal consistency on HighREV. All crops are brightened with the same gamma correction.}
\label{fig:temporal_consistency}
\end{figure}

Figure~\ref{fig:qualitative_rgb} compares RGB deblurring results on GoPro and HighREV. Several baselines leave a bluish tint along the edge of the light-colored bag and produce jagged or blurred edges where the checkerboard squares meet. TECU-Net reduces the color mixing along the bag boundary and restores a sharper junction between the light and dark squares. It also better preserves the outline of the red heart on the sign. In Figure~\ref{fig:temporal_consistency}, we show reconstructions from AFB, REFID, and TECU-Net at frames 1, 6, and 11 from the same HighREV exposure window. In the AFB and REFID results, the edges of the letters T and O are blurred in frame 1 and become more defined in later frames, so the sharpness of the lettering varies across target times. TECU-Net keeps the visible contours of both letters more consistent across all three frames as the sign moves left, following the motion in the ground truth.

\subsection{Ablation Study}
\label{sec:ablation}
Table~\ref{tab:ecf_ablation} compares six variants (A--F) with the full model (G) on GoPro.

\begin{table}[htbp]
\centering
\caption{Ablation study on GoPro. Metrics are averaged over all 11 target frames at full resolution. PSNR is reported in dB.}
\label{tab:ecf_ablation}
\small
\setlength{\tabcolsep}{0.8pt}
\renewcommand{\arraystretch}{1.1}
\begin{tabular*}{\columnwidth}{@{\extracolsep{\fill}}lcccrr@{}}
\hline
\textbf{ID} & \textbf{TAMCE} & \textbf{Freq. branch} & \textbf{TTCU} & \textbf{PSNR} & \textbf{SSIM} \\
\hline
A & Voxel + time & Local FFT & On & 32.39 & 0.951 \\
B & Offset only & Local FFT & On & 32.83 & 0.955 \\
C & Full & Fourier unit off & On & 32.45 & 0.952 \\
D & Full & No FFT/IFFT & On & 32.61 & 0.954 \\
E & Full & Global FFT & On & 31.17 & 0.947 \\
F & Full & Local FFT & Off & 33.13 & 0.957 \\
\shortstack[l]{\textbf{G}\\[-1pt]{\scriptsize (full model)}} & Full & Local FFT & On & \textbf{33.26} & \textbf{0.959} \\
\hline
\end{tabular*}
\end{table}

\noindent\textbf{Target-time conditioning.} Compared with the full model (G), directly combining the event voxel grid with the target-time embedding (A) reduces PSNR by 0.87~dB. Retaining only the encoded sampling offsets (B) narrows this gap to 0.43~dB. These results suggest that modeling spatial correspondences improves target-time conditioning and that aligned event features provide complementary structural information.

\noindent\textbf{Local frequency processing.} Variant C replaces the learned Fourier unit with a zero output, retaining the surrounding projections and residual path. Variant D skips FFT and IFFT and keeps the learned operations on spatial features in each local window. Compared with the full model (G), C and D achieve PSNRs that are 0.80~dB and 0.64~dB lower, respectively. These comparisons support the use of the learned Fourier unit and its Fourier transforms. Variant E applies FFT to the entire feature map and shows the largest PSNR drop relative to G, at 2.09~dB. This result suggests that local FFT windows are better suited to handling blur that varies across image regions.

\begin{figure}[!htbp]
    \centering
    \includegraphics[width=\columnwidth]{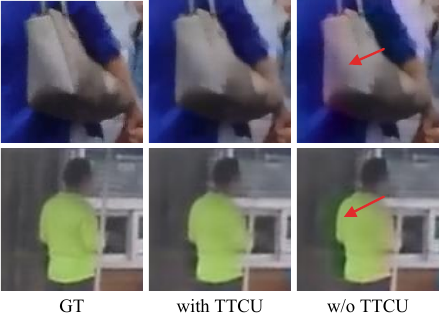}
    \caption{Qualitative TTCU ablation on GoPro.}
    \label{fig:ttcu_ablation}
\end{figure}

\noindent\textbf{Color unmixing.} Using the backbone's RGB output directly without TTCU (F) reduces PSNR by 0.13~dB. Since TTCU corrects chrominance while preserving backbone luminance, we measure the full-frame root mean square error (RMSE) between the predicted and ground-truth Cb and Cr channels in the BT.601 YCbCr color space, defined by the International Telecommunication Union Radiocommunication Sector~\cite{itu2011bt601}. We multiply each frame's RMSE by 255 and average across frames. Across all 12,221 GoPro evaluation frames, TTCU reduces chrominance RMSE from 1.510 to 1.428, a relative reduction of 5.4\%. Figure~\ref{fig:ttcu_ablation} shows examples of reduced color mixing near motion boundaries.

\vspace{-5mm}
\section{CONCLUSION}
\label{sec:conclusion}
We presented TECU-Net for reconstructing sharp frames at arbitrary times from a single blurred RGB image and its corresponding events. On GoPro, aligning event features and retaining their offsets improves reconstruction over directly combining the voxel grid with a target-time embedding. Processing local spectra also yields higher PSNR than processing a single global spectrum. Color unmixing reduces full-frame chrominance RMSE by 5.4\% on GoPro and visibly reduces color mixing near motion boundaries. With 2.465~M parameters, TECU-Net achieves the highest RGB PSNR and SSIM among the evaluated methods on both GoPro and HighREV. However, reconstruction remains challenging in regions with sparse or no events, where limited temporal information makes it difficult to recover fine structures and accurate colors. Future work will explore adaptive fusion of image and event features based on local event reliability.

\section*{ACKNOWLEDGEMENTS}
This work used computing resources from the General Use Program (via HAIRDESC) and the Multidisciplinary Cooperative Research Program at the Center for Computational Sciences, University of Tsukuba. We also thank NEC Corporation (Tokyo, Japan) for supporting our research on event-guided deblurring.

\vspace{-5mm}
\bibliographystyle{apalike}
{\small\bibliography{example}}

\end{document}